\documentclass[letterpaper]{article} % DO NOT CHANGE THIS
\usepackage{aaai2027}  % DO NOT CHANGE THIS
\usepackage[hyphens]{url}  % DO NOT CHANGE THIS
\usepackage{graphicx} % DO NOT CHANGE THIS
\usepackage{natbib}  % DO NOT CHANGE THIS AND DO NOT ADD ANY OPTIONS TO IT
\usepackage{caption} % DO NOT CHANGE THIS AND DO NOT ADD ANY OPTIONS TO IT
\usepackage{algorithm}
\usepackage{algcompatible}
\usepackage{algpseudocode}
\usepackage{algorithmicx}
\usepackage{algpseudocode}
\usepackage{newfloat}
\usepackage{listings}
\DeclareCaptionStyle{ruled}{labelfont=normalfont,labelsep=colon,strut=off} % DO NOT CHANGE THIS
\floatstyle{ruled}
\newfloat{listing}{tb}{lst}{}
\floatname{listing}{Listing}

\usepackage{booktabs}
\usepackage{amsmath}
\usepackage{amssymb}
\usepackage{amsfonts}
\DeclareMathOperator*{\argmax}{arg\,max}

\usepackage{comment}
\title{Spectral Perturbation based Active Learning for Tiny Object Detection}
\author {
    Shreyangshu Bera\textsuperscript{\rm 1},
    Md Shazid Islam\textsuperscript{\rm 1},
    Saketh Bachu\textsuperscript{\rm 2}\thanks{The majority of this work was completed while the author was at the University of California, Riverside.},
    B.S. Manjunath\textsuperscript{\rm 3},
    Amit Roy-Chowdhury\textsuperscript{\rm 1}
}
\affiliations{
    \textsuperscript{\rm 1}University of California, Riverside\\
    \textsuperscript{\rm 2}EvenUp Inc.\\
    \textsuperscript{\rm 3}University of California, Santa Barbara\\
    \{sbera004, misla048, sbach008, amitrc\}@ucr.edu, manj@ucsb.edu
}

\begin{document}

\maketitle

\begin{abstract}

Tiny Object Detection (TOD) continues to struggle on standard benchmarks and in practice, this issue is exacerbated by the high cost and labor of annotating tiny targets. Active Learning (AL) can mitigate this labeling burden, but current methods falter in TOD because standard uncertainty metrics inspect only detected predictions, ignoring pervasive false negatives. To surface these false negatives, we probe the model's feature representations in the frequency domain. We observe that after deep convolutional encoding, the discriminative information of tiny objects is concentrated predominantly in the low-to-mid frequency band, while high-frequency components contain a greater proportion of aliased residuals. Based on this insight, we propose SALT (\textbf{S}pectral perturbation based \textbf{A}ctive \textbf{L}earning for \textbf{T}iny Object Detection), which applies adaptive low-pass filtering to the feature map and compares predictions before and after filtering, revealing missed detections that emerge and fragile detections that collapse. These discrepancy signals reveal where the model's tiny-object representations are underrepresented, prioritizing those samples for annotation to maximize detection performance. SALT outperforms existing AL methods in nearly all settings across four TOD benchmarks and three detector architectures. Using 25\% of the training images, SALT even performs better than models trained on complete labeled data, specifically on RareSpot with YOLOv5, as well as on VisDrone with Faster R-CNN in terms of AP$_{50}$ and FCOS in terms of AP.

\end{abstract}

\section{Introduction}
\label{sec:intro}

TOD has critical applications in aerial surveillance, autonomous driving, maritime rescue and wildlife monitoring~\cite{hua2025survey, zhu2021detection, zhang2025rarespotspottingsmallrare, Cheng_2023, yu2019scalematchtinyperson}, yet it remains one of the most challenging problems in modern object detection. Tiny objects occupy fewer than $16 \times 16$ pixels~\cite{9413340}, resulting in weak feature responses after convolutional encoding and making their appearance nearly indistinguishable from background clutter~\cite{bian2025feature, Sun_2025_CVPR, yu2019scalematchtinyperson}. Beyond the detection challenge itself, annotating objects at this scale is particularly tedious as it demands domain-specific expertise, imposes a high cognitive load on annotators, and remains prone to frequent labeling errors~\cite{app152211882}, making fully supervised training with fully annotated large datasets prohibitively expensive. Although AL offers a principled solution by iteratively selecting the most informative samples from a large unlabeled pool for expert annotation, its effectiveness in TOD remains limited.
\begin{figure}[t]
    \centering
    \includegraphics[width=0.47\textwidth]{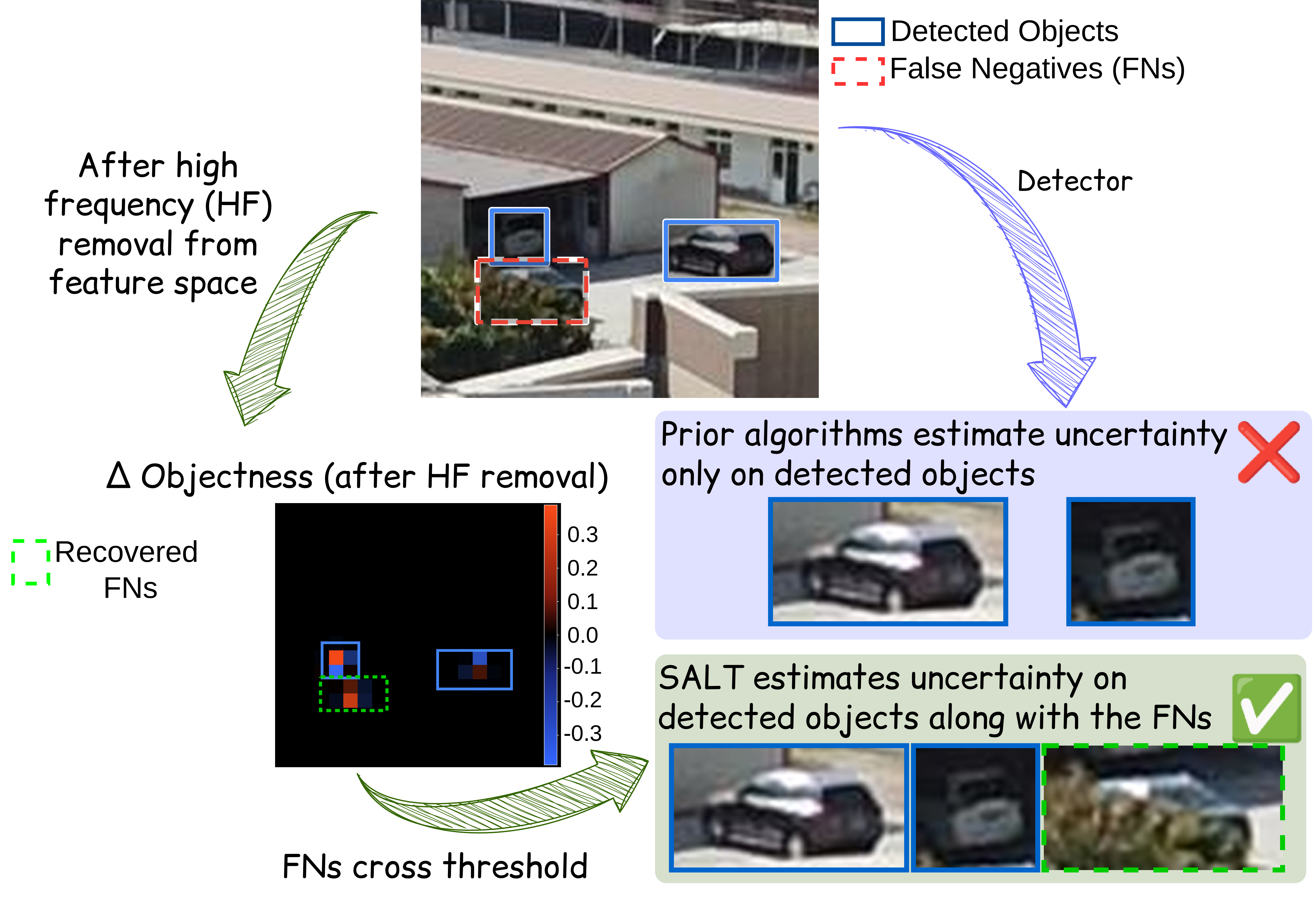}
\caption{\textbf{Difference between existing AL methods and SALT.} Prior acquisition functions estimate uncertainty based only on detected boxes, leaving missed objects (red dashed box, ``FNs’’) unselected. SALT instead applies low-pass filtering to the feature space and compares the detector's predictions before and after filtering. Suppressing unreliable high-frequency components pushes weak tiny-object activations above threshold ($\Delta$ Objectness), so latent FNs emerge as new detections (green dashed box, ``Recovered FNs''). Incorporating these recovered FNs alongside detected objects yields a better assessment of image-level model uncertainty.}
\label{fig:teaser}
\end{figure}

\begin{figure}[t]
\centering
\includegraphics[width=0.85\linewidth]{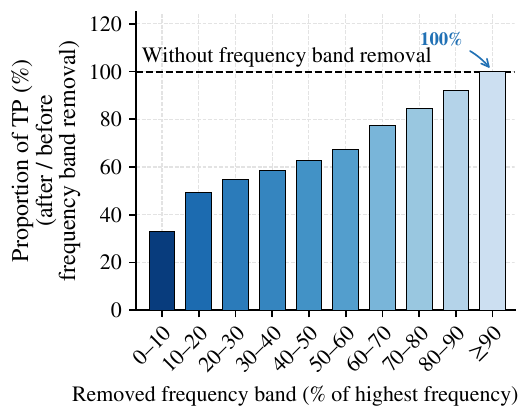}
  \caption{\textbf{Effect of removing one frequency band on TOD.}
  Each bar removes one frequency band from feature map $P_3$ of a
  YOLOv5 model trained on the full VisDrone \texttt{train} set. The bar shows the share of
  true positives on tiny objects (area $< 256$ pixels) that the
  detector still finds on the VisDrone \texttt{test} set, compared with no removal (dashed line,
  100\%). Each band covers a range of radial frequencies across all
directions, expressed as a percentage of the highest
frequency the feature map can represent.}
\label{fig:band_removal}
\end{figure}

A closer inspection reveals that this limitation arises from how existing AL acquisition functions are formulated for object detection. Most current methods operate exclusively on post-threshold predictions, quantifying informativeness only over detected bounding boxes. For tiny objects, the dominant source of error is not misclassification, but complete detection failure. Acquisition functions that evaluate uncertainty only among detected objects therefore operate on a minority of relevant signals, leaving the model’s true blind spots entirely unselected. Addressing this limitation requires probing the feature representations rather than their filtered outputs.

In this paper, we identify the frequency structure of tiny-object features as the key to exposing these blind spots. In convolutional neural networks, deeper stages progressively attenuate spatial information~\cite{li2020waveletintegratedcnnsnoiserobust, zhang2019makingconvolutionalnetworksshiftinvariant}, and tiny objects, lacking sufficient spatial extent, concentrate most of their discriminative signal in low-to-mid frequency bands~\cite{Sun_2025_CVPR}. We verify this empirically in Fig.~\ref{fig:band_removal}: removing the lowest (0--10)\% of the frequency spectrum from the highest-resolution feature map of the feature pyramid network (FPN) reduces the number of true-positive tiny-object detections to 32.9\% of that without filtering, whereas removing the highest band ($\geq$90\%) keeps it at 100\%. This high-frequency band contains substantial aliasing noise introduced by downsampling (Fig.~\ref{fig:aliasing}, Sec.~\ref{sec:ablation}). This spectral separation provides a principled perturbation strategy. By applying low-pass filtering to the feature map and comparing predictions before and after filtering, we can reveal missed objects that emerge (Fig.~\ref{fig:teaser}) and fragile detections that collapse, exposing a subset of previously missed objects that existing AL acquisition functions cannot directly assess. We formalize these behavioral discrepancies into an image-level spectral instability score. By selecting images based on this metric, SALT targets the model's most brittle predictions to maximize label efficiency.

Our contributions are summarized as follows: (i)~We identify the annotation bottleneck as an overlooked barrier in TOD, and show that it can be considerably alleviated by selecting samples that target the dominant source of error in tiny-object detectors, including complete detection failure. (ii)~We propose a spectral perturbation-based sampling strategy that identifies the most informative images for annotation by probing detector weaknesses beyond post-threshold predictions. (iii)~Extensive experiments on four TOD benchmarks across three detection architectures show that SALT outperforms existing active learning methods, with the largest gains at low annotation budgets, and in some settings exceeds fully supervised performance while labeling only a fraction of the training images.
\section{Related Work}

\paragraph{\textbf{Tiny Object Detection.}} Existing approaches to TOD primarily improve
detector architectures, training pipelines, or data
augmentation~\cite{nikouei2025small, hua2025survey, liu2021survey}. Architecture-based
methods enhance tiny-object representations through multi-scale feature
fusion~\cite{Lin_2017_CVPR, zhang2025rarespotspottingsmallrare} or super-resolution of
low-resolution regions prior to detection~\cite{sr_tod, 10075555, 10663237}. Others
modify the training pipeline through receptive-field-based label
assignment~\cite{xu2022rfla}, classification-based localization for more stable
gradients~\cite{sun2025uncertainty}, or frequency-signature amplification that
suppresses high-frequency noise while sharpening tiny-object
saliency~\cite{Sun_2025_CVPR}. Data augmentation such as copy-paste and context-aware
augmentation~\cite{bosquet2023full, kisantal2019augmentation, zhang2025rarespotspottingsmallrare}
synthetically increases the frequency of tiny objects during training.

While these methods assume access to fully labeled datasets, SALT addresses a preceding challenge, the annotation bottleneck that arises from the difficulty and cost of labeling tiny objects. By selecting which samples are most worth annotating, SALT substantially reduces the labeling effort needed to achieve performance competitive with fully supervised methods.

\paragraph{\textbf{Active Learning for Object Detection.}} \label{par:al_for_od}
Active learning strategies are generally classified as
uncertainty-based~\cite{MIAOD2021, riis2022bayesian, zong2024bidirectional, joshi2009multi, lewis1994heterogeneous},
diversity-based~\cite{Sinha_2019_ICCV, Wu_2021_ICCV, sener2018activelearningconvolutionalneural},
or hybrid~\cite{Settles2009ActiveLL, zhan2022comparativesurveydeepactive, Kumar2020ActiveLQ, divproto, yang2024plugplayactivelearning, cdal}.
Uncertainty-based methods select samples where the model is least confident, measured by
entropy, margin~\cite{scheffer2001active, balcan2007margin, roth2006margin}, or
gradient-based criteria~\cite{gal2017deepbayesianactivelearning, al_test_classifier, badge};
in detection these are often extended with localization
instability~\cite{MIAOD2021, Yoo2019LearningLF, kao2018localizationawareactivelearningobject, Choi_2021_ICCV}.
Diversity-based methods such as CoreSet~\cite{sener2018activelearningconvolutionalneural}
instead select samples that cover the unlabeled distribution. Among hybrid methods,
CDAL~\cite{cdal} quantifies contextual diversity across spatial regions,
PPAL~\cite{yang2024plugplayactivelearning} balances classification and localization
hardness before diversifying queries through category-conditioned matching, and DUA~\cite{yamani2024active} aggregates box uncertainty per class to favor images with
diverse uncertain classes in UAV imagery.

These methods have proven effective for general object detection, but face a fundamental limitation in the TOD setting as they quantify informativeness only over detected predictions, offering no mechanism to identify samples where objects are missed entirely. SALT addresses this gap by probing the detector's internal feature representations through spectral perturbation, capturing both fragile detections and missed objects without any modification to the detector architecture, training procedure, or loss function.

\section{Method}

\begin{figure}[t]
  \centering
  \includegraphics[width=0.48\textwidth]{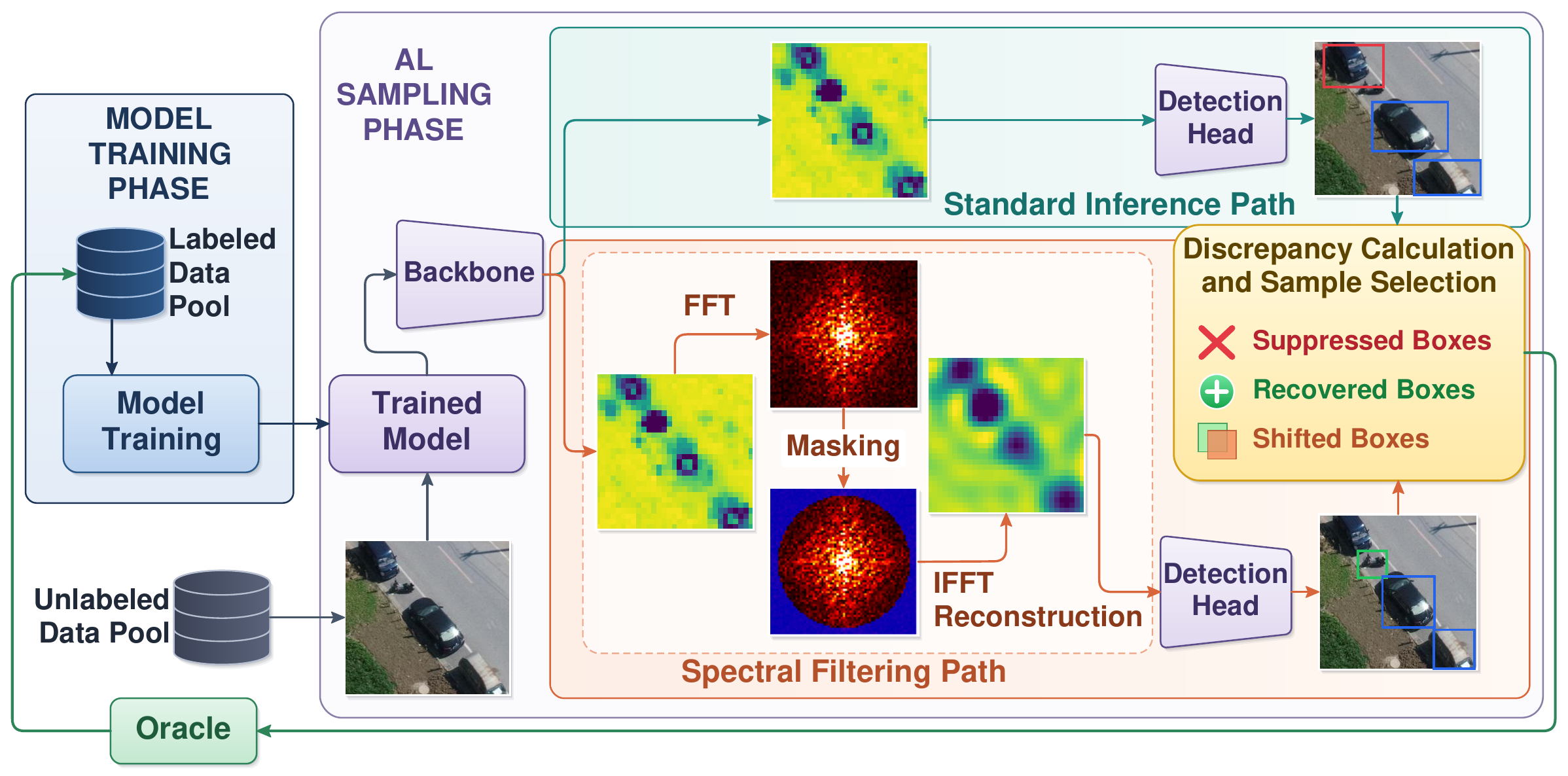}
  \caption{\textbf{Overview of the SALT framework.} A trained detector processes each unlabeled image through two parallel paths: a \emph{standard inference path} using unmodified FPN features, and a \emph{spectral filtering path} that applies adaptive low-pass filtering to the $P_3$ feature map via FFT, frequency masking, and IFFT reconstruction (Sec.~\ref{sec:spectral_filtering}). Comparing predictions from both paths reveals three discrepancy signals: detections that collapse after filtering (in red), recovered detections (in green), and matched detections whose confidence or location shifts (in blue). These signals are aggregated into a spectral instability score to rank samples for oracle annotation (Sec.~\ref{sec:instability_score}).}
  \label{fig:algorithm}
\end{figure}

\subsection{Problem Definition}
\label{sec:problem_definition}
Let $\mathcal{D} = \{x_i\}_{i=1}^{N}$ denote a large-scale TOD dataset. Our objective is to maximize detection performance while labeling only a small fraction of $\mathcal{D}$, minimizing the performance gap between a model trained on this limited subset and one trained under full supervision. We formalize this through pool-based batch AL~\cite{sener2018activelearningconvolutionalneural, Choi_2021_ICCV, divproto, yang2024plugplayactivelearning}. At round $t \geq 0$, $\mathcal{D}$ is partitioned into a labeled set $\mathcal{L}_t$ and an unlabeled pool $\mathcal{U}_t$:
\begin{equation}
\mathcal{D} = \mathcal{L}_t \cup \mathcal{U}_t, \qquad \mathcal{L}_t \cap \mathcal{U}_t = \emptyset, \qquad |\mathcal{L}_0| \ll |\mathcal{U}_0|
\end{equation}
where $\mathcal{L}_t = \{(x_i, y_i)\}_{i=1}^{|\mathcal{L}_t|}$ contains images with bounding box coordinates and class labels, and $\mathcal{U}_t = \{x_j\}_{j=1}^{|\mathcal{U}_t|}$ is the unlabeled pool. The initial labeled set $\mathcal{L}_0$ is obtained by randomly sampling and annotating a small seed set from $\mathcal{D}$.

An object detector $f_{\theta_t}: \mathbb{R}^{H \times W \times 3} \rightarrow \mathbb{R}^{M \times (C+5)}$ is trained on $\mathcal{L}_t$, mapping an input image of spatial dimensions $H \times W$ to $M$ detections, where each prediction contains 4 bounding box coordinates, 1 confidence score, and $C$ class probabilities. The goal is to design an acquisition function $\phi: \mathcal{U}_t \rightarrow \mathbb{R}$ that assigns an informativeness score to each unlabeled sample. The active learning process runs for $K$ acquisition rounds with a total annotation budget $b$ beyond the seed set. At each round $t$, the acquisition function selects a query set $\mathcal{S}_t \subset \mathcal{U}_t$ with $|\mathcal{S}_t| = k = b/K$ comprising the highest-scoring samples. The selected samples are annotated by an oracle and added to the labeled pool, yielding $\mathcal{L}_{t+1} = \mathcal{L}_t \cup \mathcal{S}_t$ and $\mathcal{U}_{t+1} = \mathcal{U}_t \setminus \mathcal{S}_t$. The model is then retrained on $\mathcal{L}_{t+1}$ to obtain $f_{\theta_{t+1}}$. This process repeats until the total budget is exhausted, so the detector is trained $K+1$ times in total: once on the seed set and once after each acquisition round.

Our approach, illustrated in Fig.~\ref{fig:algorithm} and summarized in Algorithm~\ref{alg:salt}, computes $\phi(x_i)$ by applying adaptive low-pass filtering to the highest-resolution FPN feature map and comparing the detector's predictions with and without filtering. The resulting prediction discrepancies are aggregated into a spectral instability score (Sec.~\ref{sec:instability_score}) that serves as the acquisition function.

\begin{algorithm}[t]
\caption{SALT sampling and retraining}
\label{alg:salt}
\begin{algorithmic}[1]
\Require Unlabeled pool $\mathcal{U}_0$, seed labeled set $\mathcal{L}_0$, detector $f_\theta$,
acquisition rounds $K$, per-round budget $k$, weights $\alpha, \beta$, thresholds
$\tau_{\text{match}}, \tau_{\text{lr}}$, grid $\mathcal{R}$
\Ensure Labeled set $\mathcal{L}_K$ and trained detector $f_{\theta_K}$
\For{$t = 0$ \textbf{to} $K-1$}
    \State Train $f_{\theta_t}$ on $\mathcal{L}_t$
    \State $\rho^\star \gets \argmax_{\rho \in \mathcal{R}} F_1\big(P(\rho), R(\rho)\big)$
    on $\mathcal{L}_t$ \Comment{calibrate preservation ratio (Sec.~\ref{sec:spectral_filtering})}
    \ForAll{$x \in \mathcal{U}_t$}
        \State $\mathbf{B}_{\text{orig}} \gets \mathrm{Head}(\{P_3, P_4, P_5\})$
        \Comment{standard inference}
        \State $\tilde{P}_3 \gets \mathrm{IFFT}\big(\mathrm{FFT}(P_3) \odot M_{\mathrm{LP}}(\rho^\star)\big)$
        \Comment{low-pass filter, Eq.~\eqref{eq:mask}}
        \State $\mathbf{B}_{\text{filt}} \gets \mathrm{Head}(\{\tilde{P}_3, P_4, P_5\})$
        \Comment{filtered inference}
        \State Match $\mathbf{B}_{\text{orig}}, \mathbf{B}_{\text{filt}}$ by IoU at $\tau_{\text{match}}$
        \State $\mathbf{B}_{\text{val}} \gets \{ b \in \mathbf{B}_{\text{filt}} - \mathbf{B}_{\text{orig}} : \hat{p} \geq \tau_{\text{lr}} \}$
        \Comment{LR-validated recovered boxes, Eq.~\eqref{eq:bval}}
        \State $D \gets \sum_{(b^o, b^f) \in \mathbf{B}_{\text{orig}} \cap \mathbf{B}_{\text{filt}}} \delta$
        \Comment{matched-pair discrepancy, Eq.~\eqref{eq:delta}}
        \State $\phi(x) \gets |\mathbf{B}_{\text{val}}| + \alpha\,|\mathbf{B}_{\text{orig}} - \mathbf{B}_{\text{filt}}| + \beta\, D$
    \EndFor
    \State $\mathcal{S}_t \gets \argmax_{\mathcal{S} \subseteq \mathcal{U}_t,\, |\mathcal{S}|=k} \sum_{x \in \mathcal{S}} \phi(x)$
    \Comment{top-$k$ selection}
    \State $\mathcal{L}_{t+1} \gets \mathcal{L}_t \cup \mathcal{S}_t$,\quad
    $\mathcal{U}_{t+1} \gets \mathcal{U}_t \setminus \mathcal{S}_t$
    \Comment{oracle annotates $\mathcal{S}_t$}
\EndFor
\State Train $f_{\theta_K}$ on $\mathcal{L}_K$ \Comment{final model}
\end{algorithmic}
\end{algorithm}

\subsection{Adaptive Spectral Filtering in Feature Space}
\label{sec:spectral_filtering}
We ground our spectral perturbation strategy in an analysis of how successive downsampling stages in the convolutional backbone reshape the frequency content of feature maps. The argument applies to any strided encoder. We instantiate it using the cumulative stride structure common to recent detection backbones ~\cite{He_2016_CVPR, Wang_2020_CVPR_Workshops}. 

\paragraph{\textbf{Spectral concentration of tiny-object representation.}}
Modern detection backbones progressively reduce spatial resolution by a factor of 2 across stages $\ell = 0, 1, \dots, L$, yielding dimensions $H_\ell = H_0 / 2^\ell$. By the Nyquist sampling theorem, the maximum representable frequency along the spatial dimension at stage $\ell$ is $f_\ell^{\max} = H_\ell / 2 = H_0 / 2^{\ell+1}$. For an object with a spatial extent of $d \times d$ pixels,
we associate a characteristic spatial frequency
$f_{\mathrm{obj}} = H_0/d$ based on its spatial extent. We define its normalized bandwidth consumption at level $\ell$ as:
\begin{equation}
\bar{f}_{\mathrm{obj}}^{(\ell)} = \frac{f_{\mathrm{obj}}}{f_\ell^{\max}} = \frac{2}{d / 2^\ell}.
\end{equation}
As $d$ shrinks, $\bar{f}_{\mathrm{obj}}^{(\ell)}$ approaches 
and eventually exceeds 1.0, limiting the representation of 
fine spatial details. For instance, at level $P_3$ ($\ell=3$), 
a tiny object ($d \leq 16$) yields $\bar{f}_{\mathrm{obj}}^{(3)} \geq 1.0$, whereas a $64 \times 64$ object consumes only $\bar{f}_{\mathrm{obj}}^{(3)} = 0.25$. Since conventional strided convolutions do not explicitly incorporate anti-aliasing filters prior to downsampling, frequency components beyond the Nyquist limit can fold back into the representable frequency spectrum~\cite{zhang2019makingconvolutionalnetworksshiftinvariant}. Our empirical analysis (Figs.~\ref{fig:band_removal} and~\ref{fig:aliasing}) indicates that tiny-object detection relies predominantly on low-to-mid frequency components, while higher frequency bands contain a greater proportion of aliased energy.

\paragraph{\textbf{Radial low-pass filtering.}} The preceding analysis suggests that suppressing high-frequency components at $P_3$ can reduce aliased energy while retaining frequency components important for tiny-object detection. 
Motivated by this observation, we apply a controlled low-pass filter. Given a feature map $P \in \mathbb{R}^{C \times H_3 \times W_3}$, each channel $P_c$ is transformed via a 2D DFT:
\begin{equation}\label{eq:fft}
  \hat{P}_c(u,v)
  = \sum_{h,w} P_c(h,w)\,
      e^{-2\pi i \left(\frac{uh}{H_3} + \frac{vw}{W_3}\right)}
\end{equation}
where $(u,v)$ denote the spatial frequency indices. We construct a binary low-pass mask based on the normalized frequency distance from the DC component:
\begin{equation}\label{eq:mask}
  M_{\mathrm{LP}}(u,v) = \mathbf{1}\!\left[\sqrt{\left(\frac{u}{H_3/2}\right)^2 + \left(\frac{v}{W_3/2}\right)^2} \leq \rho\right]
\end{equation}
where $\rho$ is the spectral preservation ratio. The filtered feature map is obtained by element-wise masking in the frequency domain followed by the inverse DFT:
\begin{equation}\label{eq:ifft}
  \tilde{P}_c = \mathrm{Re}\!\left(
      \mathcal{F}^{-1}\!\left(
        \hat{P}_c \odot M_{\mathrm{LP}}
      \right)
    \right).
\end{equation}
The ratio $\rho$ trades off two failure modes -- too small 
a value may discard mid-frequency object signal, while too 
large a value may retain aliased high-frequency clutter 
that interferes with tiny-object detection. We calibrate $\rho$ on the labeled pool $\mathcal{L}_t$, whose ground
truth lets us measure how well each candidate value converts the detector's own missed
objects into recovered detections. For each candidate $\rho$ over a small grid, we run
the dual forward pass on every labeled image and, treating the detector's false negatives as the target set, measure the \emph{precision} of the recovered detections
(the fraction of recovered boxes that are genuine misses) against their \emph{recall}
(the fraction of misses recovered). We select the $\rho$ maximizing the $F_1$ balance of
the two, breaking ties toward the mildest perturbation so that as much object-relevant
spectrum as possible is retained. Since $\mathcal{L}_t$ grows across acquisition rounds,
$\rho$ can be recalibrated at each round as the labeled statistics shift. We apply this filtering exclusively to $P_3$, the highest-resolution FPN feature map, since it is assigned the smallest object-detection scale across both anchor-based and anchor-free detectors~\cite{yolov3, Lin_2017_CVPR}.

\subsection{Spectral Instability Score}
\label{sec:instability_score}
The dual forward pass yields two prediction sets from the same image, one from the
original $P_3$ features and one from the spectrally filtered $\tilde{P}_3$.
\begin{equation}\label{eq:pred_sets}
  \mathbf{B}_{\mathrm{orig}} = \mathrm{Head}(\{P_3, P_4, P_5\}),
  \quad
  \mathbf{B}_{\mathrm{filt}} = \mathrm{Head}(\{\tilde{P}_3, P_4, P_5\}).
\end{equation}

We quantify the discrepancy between these two sets by identifying suppressed detections,
newly emerged objects, and spatially shifted predictions, and aggregate them into a
single acquisition score for an image.

\begin{figure}[t]
  \centering
  \includegraphics[width=0.48\textwidth,trim=0 0 0 0,clip]{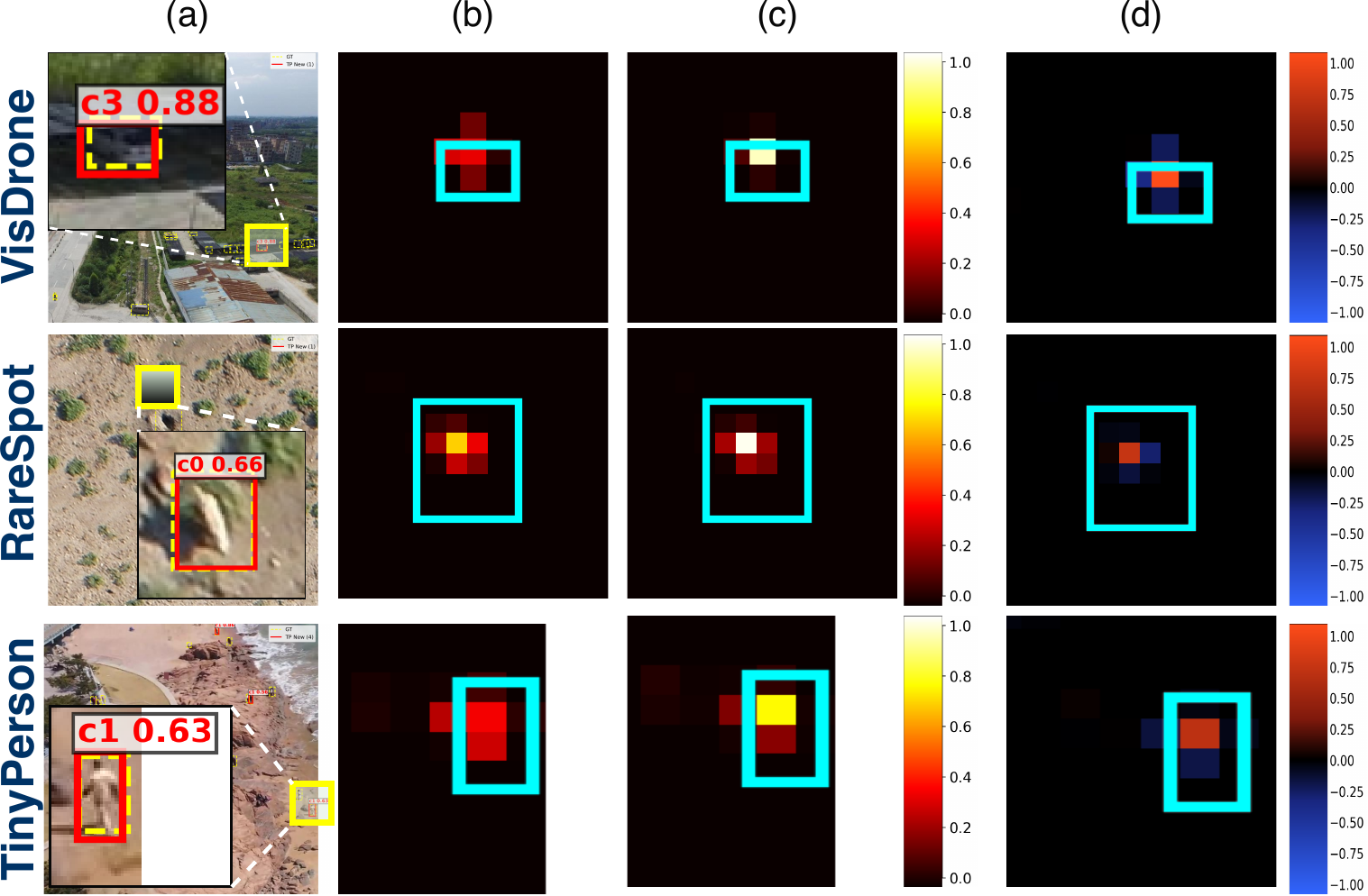}
  \caption{\textbf{Detection head activations before and after spectral filtering for True Positive (TP) recovered boxes across three datasets.} \textbf{(a)} Input image overlaid with ground-truth boxes ({\emph{yellow dashed}}) and newly emerged TP detections after spectral filtering (\emph{red}), with the predicted class and confidence score annotated. \textbf{(b)} Objectness map produced by the detection head on the original $P_3$ feature map. \textbf{(c)} Objectness map after adaptive low-pass filtering. \textbf{(d)} Change in Objectness score (filtered $-$ original), where \textit{red} indicates an increase and \textit{blue} indicates a decrease in objectness score. \emph{Cyan} boxes in \textbf{(b)}, \textbf{(c)} and \textbf{(d)} indicate the spatial location of the TP recovered box.}
  \label{fig:obj}
\end{figure}

\paragraph{\textbf{Box-Level Correspondence.}}
Given $\mathbf{B}_{\text{orig}} = \{b_i^o\}_{i=1}^N$ and
$\mathbf{B}_{\text{filt}} = \{b_j^f\}_{j=1}^M$, where each detection
$b = (x_1, y_1, x_2, y_2, c_{\text{conf}}, c_{\text{class}})$, we match by overlap:
$b_i^o$ pairs with $b_{j^*}^f$, $j^*(i) = \argmax_j \text{IoU}(b_i^o, b_j^f)$, and the
match is valid when $\text{IoU} \geq \tau_{\text{match}} = 0.5$. We write
$\mathbf{B}_{\text{orig}} \cap \mathbf{B}_{\text{filt}}$ for the valid matched pairs and,
overloading the difference operator, $A - B = \{\, a \in A : \max_{b \in B}
\text{IoU}(a, b) < \tau_{\text{match}} \,\}$ for the boxes in $A$ with no valid
counterpart in $B$. Comparing the two prediction sets reveals three distinct discrepancy types.
\begin{enumerate}
\item \textbf{Recovered boxes} are filtered detections with no counterpart in
    $\mathbf{B}_{\text{orig}}$, i.e.\ the residual
    $\mathbf{B}_{\text{filt}} - \mathbf{B}_{\text{orig}}$. 
These detections may be absent before filtering due to aliased high-frequency clutter interfering with the weak activations of tiny objects at $P_3$. Low-pass filtering can suppress this interference and allow them to emerge (Fig.~\ref{fig:obj}). Since some emergent boxes correspond to false positives rather than genuine objects, we retain only those verified by a lightweight per-class logistic regression (LR) classifier on RoI-Align embeddings from $\tilde{P}_3$, fit on the labeled pool $\mathcal{L}_t$ using same-class ground-truth overlap ($\mathrm{IoU} > 0.5$) as supervision. This gives the validated set
\begin{equation}\label{eq:bval}
    \mathbf{B}_{\text{val}}
    = \{\, b^f_j \in \mathbf{B}_{\text{filt}} - \mathbf{B}_{\text{orig}}
      : \hat{p}_j \geq \tau_{\text{lr}} \,\}
    \;\subseteq\; \mathbf{B}_{\text{filt}} - \mathbf{B}_{\text{orig}}.
\end{equation}

    \item \textbf{Suppressed boxes} are predicted bounding boxes detected under standard inference that have no valid match in
    $\mathbf{B}_{\text{filt}}$, i.e.\ the residual
    $\mathbf{B}_{\text{orig}} - \mathbf{B}_{\text{filt}}$. These indicate fragile detections which were critically dependent on
    high-frequency cues.

\item \textbf{Shifted boxes} are valid correspondences in
    $\mathbf{B}_{\text{orig}} \cap \mathbf{B}_{\text{filt}}$ whose predictions shift
    under filtering, either in class confidence or in localization. For a matched pair
    $(b_i^o, b_{j^*}^f)$ with class-probability vectors
    $\mathbf{p}^o_i, \mathbf{p}^f_{j^*}$, we quantify the confidence shift with the
    Jensen--Shannon (JS) divergence $\mathrm{JS}(\mathbf{p}^o_i, \mathbf{p}^f_{j^*})$,
    which is bounded and responds smoothly to confidence changes. The per-pair instability combines this confidence shift with the
    spatial drift $1 - \mathrm{IoU}(b_i^o, b_{j^*}^f)$:
    \begin{equation}\label{eq:delta}
        \delta_i =
        \underbrace{\mathrm{JS}(\mathbf{p}^o_i, \mathbf{p}^f_{j^*})}_{\text{confidence shift}}
        + \underbrace{\big(1 - \mathrm{IoU}(b_i^o, b_{j^*}^f)\big)}_{\text{spatial drift}}.
    \end{equation}
    Since a matched pair satisfies $\mathrm{IoU} \geq \tau_{\text{match}}$, the spatial
    term is bounded in $[0, 1-\tau_{\text{match}}]$, keeping both contributions on a
    comparable scale. The aggregate matched-pair discrepancy is
    $D = \sum_{(b_i^o, b_{j^*}^f)\,\in\, \mathbf{B}_{\text{orig}} \cap \mathbf{B}_{\text{filt}}} \delta_i$.
\end{enumerate}

\paragraph{\textbf{Acquisition Function.}}
The spectral instability score aggregates all three instability types:
\begin{equation}
\phi(x; f_\theta) = |\mathbf{B}_{\text{val}}| + \alpha\,|\mathbf{B}_{\text{orig}} - \mathbf{B}_{\text{filt}}| + \beta\, D,
\end{equation}
Recovered boxes receive the highest weight, reflecting their importance as potential
detections suppressed by the base model. Suppressed boxes carry an intermediate weight, as
failing to annotate them perpetuates the model's reliance on fragile high-frequency
cues. Matched-pair discrepancy contributes a fractional penalty proportional to the
degree of prediction shift. We set $\alpha = 0.67$ and $\beta = 0.17$ (sensitivity analysis in
Sec.~\ref{sec:ablation}). At each round $t$, we
select the top-$k$ unlabeled samples by instability score:
\begin{equation}
    \mathcal{S}_t = \argmax_{\mathcal{S} \subseteq \mathcal{U}_t,\; |\mathcal{S}| = k}
    \sum_{x_i \in \mathcal{S}} \phi(x_i; f_{\theta_{t}})
\end{equation}
and update $\mathcal{L}_{t+1} = \mathcal{L}_t \cup \mathcal{S}_t$ for the next training round.
\section{Empirical Evaluation}

\subsection{Experimental Setup}

We evaluate our proposed method on four TOD benchmarks: VisDrone~\cite{zhu2021detection}, TinyPerson~\cite{yu2019scalematchtinyperson}, RareSpot~\cite{zhang2025rarespotspottingsmallrare},  and SODA-A~\cite{Cheng_2023}. To demonstrate the generalizability of our spectral instability framework, we conduct experiments across three representative object detection paradigms: YOLOv5 (anchor-based, single-stage), Faster R-CNN~\cite{ren2016fasterrcnnrealtimeobject} (anchor-based, two-stage), and FCOS~\cite{tian2019fcosfullyconvolutionalonestage} (anchor-free, single-stage).  
\paragraph{\textbf{Active Learning Setup.}} 
  Following the AL framework in Sec.~\ref{sec:problem_definition}, we evaluate SALT over five budget levels: 5\%, 10\%, 15\%, 20\%, and 25\% of the full training set. Starting from an initial 5\% seed set selected at random, we perform $K=4$ acquisition rounds. In each round, we fine-tune the detector for 150 epochs. To ensure robustness and minimize the impact of random variance, all experiments are conducted with three different random seeds, and we report the mean AP$_{50}$. We compare SALT against \textbf{Random} sampling, \textbf{Entropy}, which ranks samples
by mean classification entropy, the diversity-based method
\textbf{Coreset}~\cite{sener2018activelearningconvolutionalneural}, and the hybrid
approaches \textbf{CDAL}~\cite{cdal} and
\textbf{PPAL}~\cite{yang2024plugplayactivelearning}.

\begin{figure*}[!t]
    \centering
    \includegraphics[width=0.85\textwidth]{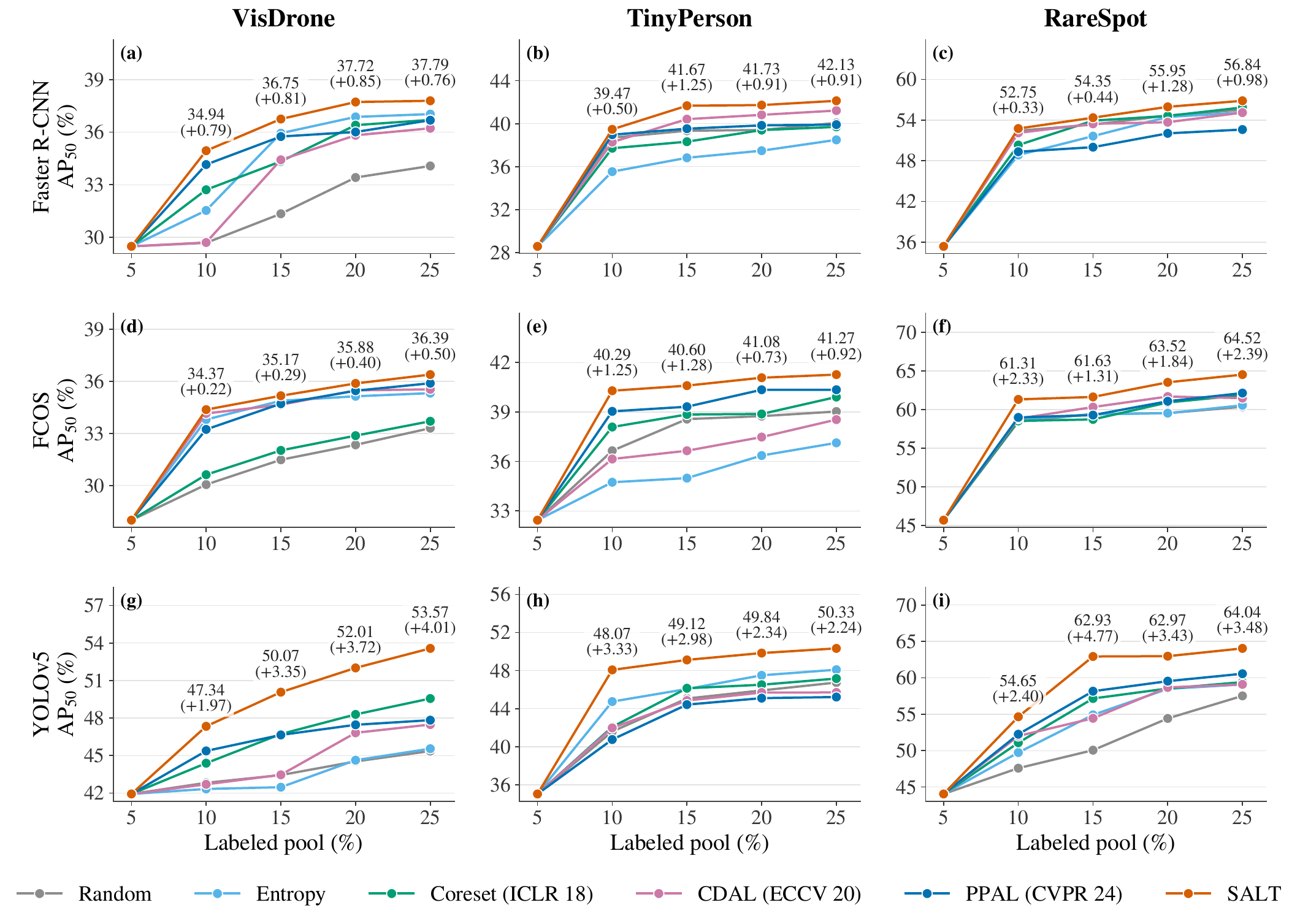}
     \caption{Comparison of SALT with established AL methods in AP$_{50}$ across annotation budgets (5\%--25\%) for Faster R-CNN (a--c), FCOS (d--f) and YOLOv5 (g--i) on the VisDrone \texttt{val} split (a, d, g), the TinyPerson \texttt{test} split (b, e, h) and the RareSpot \texttt{test} split (c, f, i). Results are averaged over three random seeds. The label above each SALT point gives its AP$_{50}$ and, in parentheses, its gain over the strongest baseline.}
    \label{fig:complete_graph}
\end{figure*}
\textbf{\begin{table}[t]
\small
\caption{\textbf{Comparison of FCOS-based methods on the VisDrone \texttt{val} split.} The \% Labeled column indicates the fraction of the full training set used for supervision. SALT uses only 25\% of training images with no architectural modifications.}
\label{tab:fcos_comparison}
\resizebox{\columnwidth}{!}{%
\begin{tabular}{l|c|c|c|c}
\toprule
Method & \% Labeled & AP & AP$_{50}$ & AP$_{s}$ \\
\midrule
FCOS~\cite{tian2019fcosfullyconvolutionalonestage} & 100\% & 19.9 & 37.7 & 11.4 \\
% FCOS w/ RFLA~\cite{xu2022rfla} & 100\% & 15.1 & 27.3 \\
FCOS w/ SET~\cite{Sun_2025_CVPR} & 100\% & 21.9 & -- & 17.9 \\
FCOS w/ UGS~\cite{sun2025uncertainty} & 100\% & 22.4 & 39.7 & 13.0 \\
SALT (FCOS) & 25\% & 20.3 & 36.4 & 12.2 \\
\bottomrule
\end{tabular}%
}
\end{table}}

\begin{table}[t]
\small
\caption{\textbf{Comparison of Faster R-CNN-based methods on the VisDrone \texttt{val} split.} The \% Labeled column indicates the fraction of the full training set used for supervision. SALT uses only 25\% of training images with no architectural modifications.}
\label{tab:frcnn_comparison}
\resizebox{\columnwidth}{!}{%
\begin{tabular}{l|c|c|c|c}
\toprule
Method & \% Labeled & AP & AP$_{50}$ & AP$_{s}$ \\
\midrule
Faster R-CNN~\cite{ren2016fasterrcnnrealtimeobject} & 100\% & 21.3 & 36.4 & 12.8 \\
Faster R-CNN w/ RFLA~\cite{xu2022rfla} & 100\% & 23.4 & 41.4 & -- \\
Faster R-CNN w/ UGS~\cite{sun2025uncertainty} & 100\% & 24.2 & 41.3 & 15.8 \\
SALT (Faster R-CNN) & 25\% & 19.9 & 37.8 & 13.4 \\
\bottomrule
\end{tabular}%
}
\end{table}
\subsection{Experimental Results}
Figs.~5 and~6 show the performance curves across annotation budgets for Faster R-CNN, FCOS and YOLOv5. We report AP$_{50}$ as the primary metric. SALT achieves the highest AP$_{50}$ in every setting except SODA-A with Faster R-CNN at the 25\% budget, where it trails PPAL by 0.33.

\paragraph{\textbf{Reducing annotation burden.}}
Tab.~\ref{tab:fcos_comparison}  and~\ref{tab:frcnn_comparison} demonstrate that SALT effectively reduces the annotation requirements for competitive TOD performance, with all comparisons conducted at the 25\% budget. On VisDrone, FCOS trained with SALT reaches 20.3 AP, outperforming the fully supervised FCOS baseline (19.9 AP). Faster R-CNN trained with SALT reaches 37.8 AP$_{50}$, higher than fully supervised Faster R-CNN (36.4 AP$_{50}$). On RareSpot, YOLOv5 trained with SALT (Fig.~\ref{fig:complete_graph})  achieves 64.04 AP$_{50}$, exceeding the fully supervised baseline of 62.5.

\begin{figure}[t]
    \centering
    \includegraphics[width=1\linewidth]{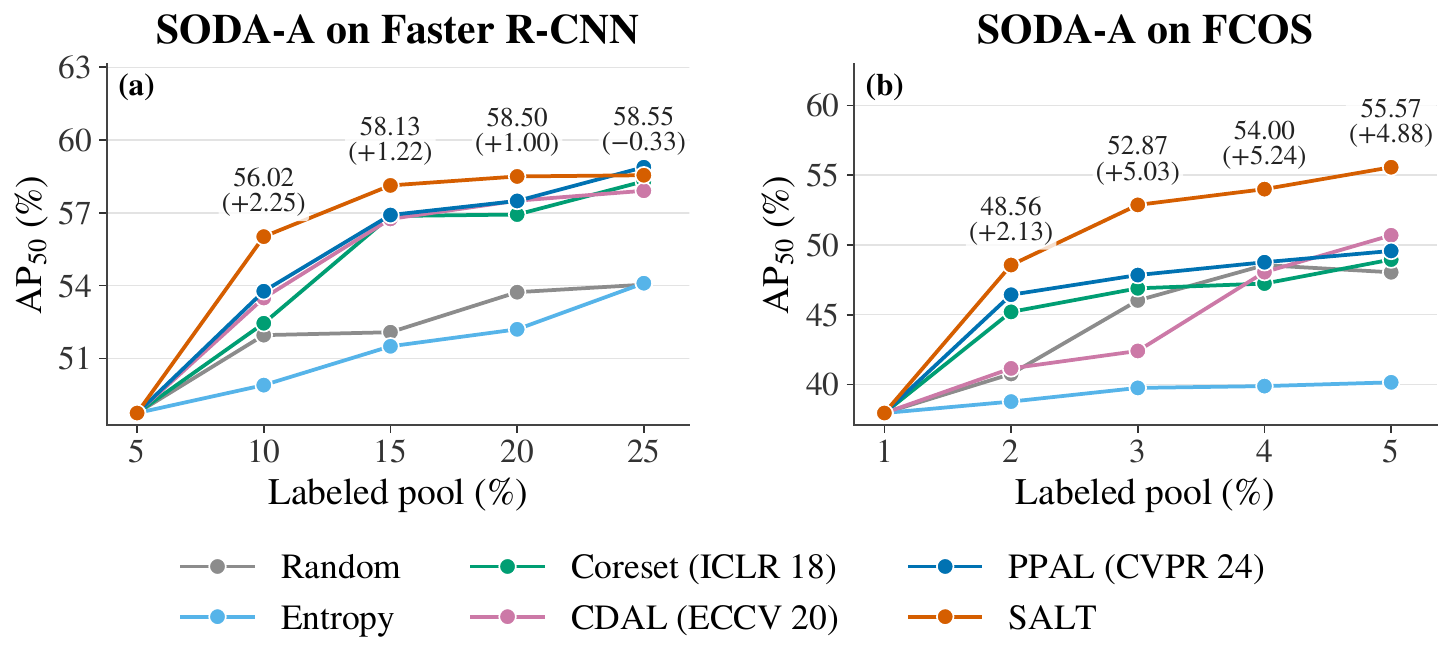}
    \caption{Comparison of SALT with established AL baselines in AP$_{50}$ on the SODA-A \texttt{test} split for (a) Faster R-CNN at 5\%--25\% and (b) FCOS at 1\%--5\% labeled data. The label above each SALT point gives its AP$_{50}$ and, in parentheses, its gain over the strongest baseline.}
    \label{fig:soda_frcnn}
\end{figure}

\paragraph{\textbf{Outperforming existing AL methods.}}
As shown in Figures~\ref{fig:complete_graph} and~\ref{fig:soda_frcnn}, SALT outperforms all baselines at nearly every budget, with the most pronounced gains at 10\%. On TinyPerson with YOLOv5 at 10\%, SALT achieves 48.07 AP$_{50}$, outperforming the strongest baseline by 3.33 points, a 7.44\% relative improvement. On VisDrone with YOLOv5 at 10\%, SALT leads by 1.97 points over PPAL. Furthermore, SALT at a given budget frequently matches or exceeds competing methods at the next higher budget level. For instance, on SODA-A with FCOS, SALT at 3\% (52.87) outperforms all baselines at 5\%, corresponding to a 40\% reduction in the number of images requiring annotation. 

We additionally compare SALT with a recent method, PAL~\cite{pal2026}, using Faster R-CNN and FCOS on TinyPerson and RareSpot at four annotation budgets from 10\% to 25\%. SALT outperforms PAL in all 16 settings. On RareSpot, the largest improvement is 6.4 AP$_{50}$, with Faster R-CNN at the 10\% budget. On TinyPerson, it is 3.5 AP$_{50}$, with Faster R-CNN at the 15\% budget.

\definecolor{goldyellow}{RGB}{255,220,0}
\definecolor{cyanbox}{RGB}{0,255,255}

\begin{figure}[t]
  \centering
  \includegraphics[width=0.48\textwidth,trim=0 0 0 0,clip]{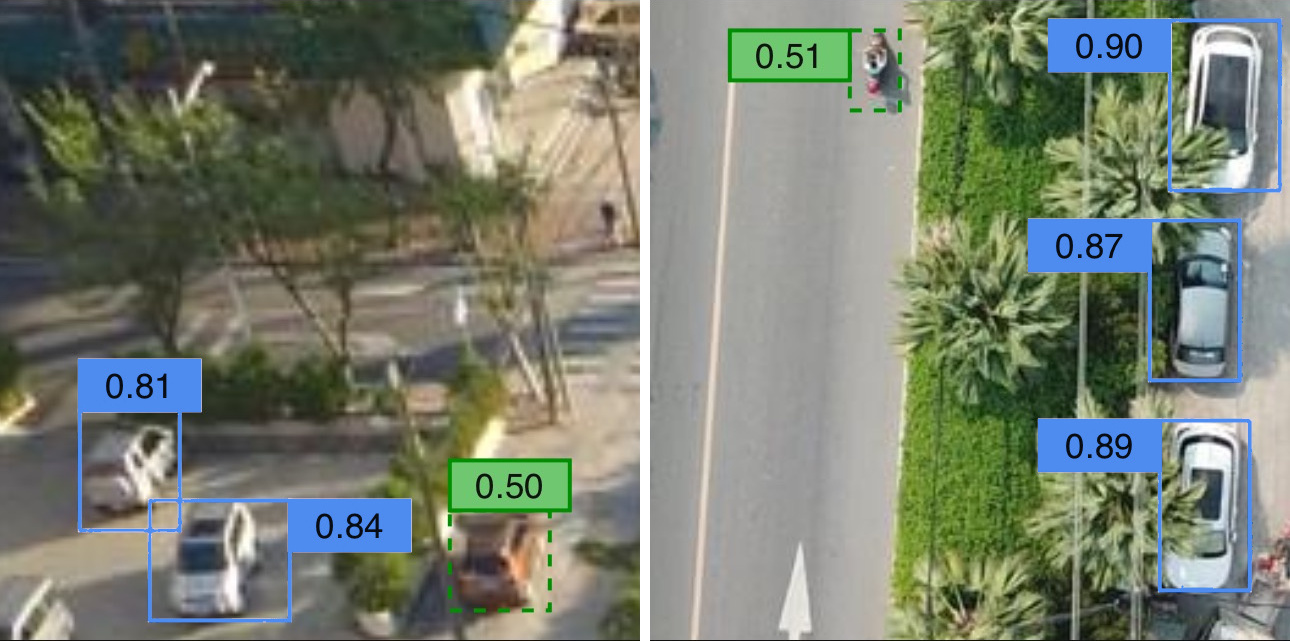}
\caption{\textbf{Images SALT selects but PPAL does not.} Each image contains
confident detections (\textbf{in blue}, with confidence scores) that
leave uncertainty-based methods like PPAL nothing to sample. SALT instead recovers
false negatives (\textbf{green
dashed}) and selects these images
for annotation.}
\label{fig:qualitative}
\end{figure}

\paragraph{Qualitative comparison.} Fig.~\ref{fig:qualitative} illustrates why SALT selects samples that uncertainty-based methods overlook. Each image contains only confident detections, so PPAL and other acquisition methods find no informative signal and leave it unselected. SALT, by perturbing the feature map and comparing the detections, recovers the false negatives in these images and selects them for annotation, targeting the missed detection that dominates the error source in TOD. 

\subsection{Ablation studies}
\label{sec:ablation}

\begin{figure}[t]
  \centering
  \includegraphics[width=\linewidth]{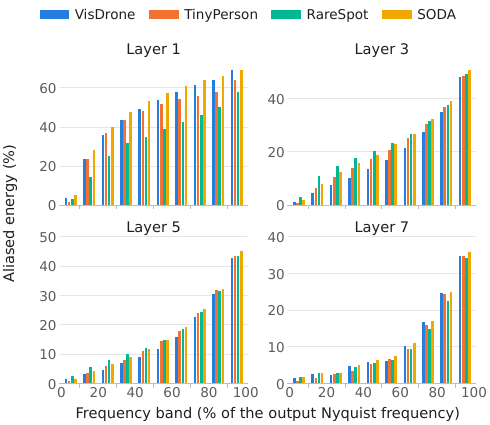}
  \caption{Share of signal energy that is aliasing, per frequency band, at four
downsampling layers of YOLOv5 (5\% of labeled images, three seeds).}
  \label{fig:aliasing}
\end{figure}
\paragraph{Aliasing across frequency bands.}
Sec.~\ref{sec:spectral_filtering} explains how downsampling
introduces aliasing into feature representations. Following prior
work~\cite{ribeiro2021convolutional}, we quantify aliasing at the
downsampling layers of YOLOv5 across all four datasets.
A stride-2 convolution can be decomposed into a stride-1 convolution
followed by subsampling. Before subsampling, we separate the
frequency components of the convolutional output into those within
and beyond the Nyquist limit of the downsampled feature map.
Subsampling both components separately allows us to distinguish
the original frequency content from the aliased content that folds
into the representable frequency bands. We denote their respective
energies by $E_{\mathrm{true}}$ and $E_{\mathrm{alias}}$.
Frequencies are grouped into radial bands based on
$r=|f|/f^{\max}_{\ell}$, where $f^{\max}_{\ell}$ is the Nyquist
frequency of the downsampled feature map. For each band, we
compute the ratio of aliased energy to the combined energy of
both components, aggregated across all channels and images.
Fig.~\ref{fig:aliasing} presents the results averaged over three
random seeds, showing a general increase in the proportion of
aliased energy towards higher-frequency bands across all
examined layers and datasets.

\begin{table}[htbp]
  \centering
    \caption{Precision and recall of recovered candidate boxes on the unlabeled pool at 5\,\% labeling budget with YOLOv5, before and after per-class LR validation. \textit{Total FN}: ground-truth objects missed by the baseline YOLOv5 detector. \textit{Spectral Candidates}: recovered boxes after spectral filtering. \textit{After LR Validation}: subset retained by the LR classifier.}
  \label{tab:logreg_ablation}
  
  \resizebox{\linewidth}{!}{
\begin{tabular}{l c cc cc}
    \toprule
    & & \multicolumn{2}{c}{\textbf{Spectral candidates}}
    & \multicolumn{2}{c}{\textbf{After LR Validation}} \\
    \cmidrule(lr){3-4} \cmidrule(lr){5-6}
    \textbf{Dataset} & \textbf{Total FN}
      & Precision & Recall
      & Precision & Recall \\
    \midrule
    VisDrone   & $\sim$210K  & 16.2\% & 3.8\%  & 28.9\% {\small(\textbf{+12.7$\uparrow$})} & 1.8\% {\small(\textbf{--2.0$\downarrow$})} \\
    TinyPerson & $\sim$10.9K & 18.2\% & 5.4\%  & 28.4\% {\small(\textbf{+10.2$\uparrow$})} & 2.1\% {\small(\textbf{--3.3$\downarrow$})} \\
    RareSpot   & $\sim$2.7K  & 19.9\% & 5.0\%  & 62.2\% {\small(\textbf{+42.3$\uparrow$})} & 2.3\% {\small(\textbf{--2.7$\downarrow$})} \\
    SODA-A     & $\sim$89.2K & 16.7\% & 11.3\% & 34.3\% {\small(\textbf{+17.6$\uparrow$})} & 6.1\% {\small(\textbf{--5.2$\downarrow$})} \\
    \bottomrule
  \end{tabular}%
  }
\end{table}

\paragraph{Precision and Recall of recovered candidate boxes.} To understand the quality of recovered boxes that emerge after spectral filtering, we examine how many correspond to actual missed objects (false negatives) and how many are artifacts (false positives) introduced by the filtering process. Tab.~\ref{tab:logreg_ablation} reports the precision and recall of recovered candidate boxes before and after per-class LR validation at the initial 5\% labeling budget. On VisDrone, the baseline detector leaves approximately 210K false negatives in the unlabeled pool. Spectral filtering alone surfaces candidates at 16.2\% precision, recovering 3.8\% of baseline false negatives. After LR validation, precision nearly doubles to 28.9\% at the cost of a modest reduction in recall, as the classifier removes the majority of false positives while retaining a substantial share of genuine recoveries. A consistent trend holds across all four datasets, where precision before LR validation ranges from 16--20\% and improves to 28--62\% after validation.

\begin{table}[t]
\centering
\small
\setlength{\tabcolsep}{8pt}
\begin{tabular}{lcc}
\toprule
\multicolumn{3}{c}{\textit{VisDrone}} \\
\midrule
Method & FCOS & Faster R-CNN \\
\midrule
Coreset    & 6.7\,$\pm$\,0.4  & 6.6\,$\pm$\,0.4 \\
CDAL        & 8.9\,$\pm$\,0.4  & 7.0\,$\pm$\,4.3 \\
PPAL        & 14.0\,$\pm$\,0.3 & 17.6\,$\pm$\,2.3 \\
SALT (ours) & \textbf{15.7\,$\pm$\,0.5} & \textbf{23.2\,$\pm$\,0.5} \\
\midrule
\multicolumn{3}{c}{\textit{TinyPerson}} \\
\midrule
Method & FCOS & Faster R-CNN \\
\midrule
Coreset    & 14.3\,$\pm$\,1.5 & 21.0\,$\pm$\,1.9 \\
CDAL        & 5.9\,$\pm$\,4.7  & 25.5\,$\pm$\,4.9 \\
PPAL        & 17.4\,$\pm$\,0.8 & 29.9\,$\pm$\,0.9 \\
SALT (ours) & \textbf{30.0\,$\pm$\,1.1} & \textbf{41.7\,$\pm$\,1.1} \\
\midrule
\multicolumn{3}{c}{\textit{SODA-A}} \\
\midrule
Method & FCOS & Faster R-CNN \\
\midrule
Coreset    & 15.3\,$\pm$\,0.3 & 28.1\,$\pm$\,1.7 \\
CDAL        & 6.8\,$\pm$\,2.3  & 8.5\,$\pm$\,8.4 \\
PPAL        & 19.7\,$\pm$\,1.0 & 33.1\,$\pm$\,2.2 \\
SALT (ours) & \textbf{26.0\,$\pm$\,0.9} & \textbf{45.0\,$\pm$\,3.3} \\
\bottomrule
\end{tabular}
\caption{\textbf{Percentage of all missed objects in the unlabeled pool captured by each method’s first selected batch.} The initial detector is trained on 5\% of the dataset. An object is considered missed if no same-class prediction satisfies both confidence $\geq 0.25$ and IoU $\geq 0.5$. All methods select an additional 5\% of the dataset using the same detector. Results are reported as mean\,$\pm$\,standard deviation over three runs.}
\label{tab:fn_round1}
\end{table}
\paragraph{Comparison of missed objects in the selected batch.}
We take the detector trained on the initial 5\% of labeled images and mark every object in the unlabeled pool that it fails to find (no predicted box of the same class with confidence at least 0.25 and IoU at least 0.5). For each AL method, we measure what percentage of them ends up in its first selected batch. Every method selects the same number of images, so a higher percentage means more of the labeling budget goes to the detector's current False Negative errors. As Tab.~\ref{tab:fn_round1} shows, SALT captures the largest share with both detectors and on all three datasets, and the margin is widest on TinyPerson and SODA, where most objects are tiny. A single round of SALT selection therefore puts much more of what the detector cannot yet see in front of the annotator. This helps explain its stronger gains in the early active-learning cycles.

\begin{figure}[!t]
    \centering
    \includegraphics[width=\linewidth]{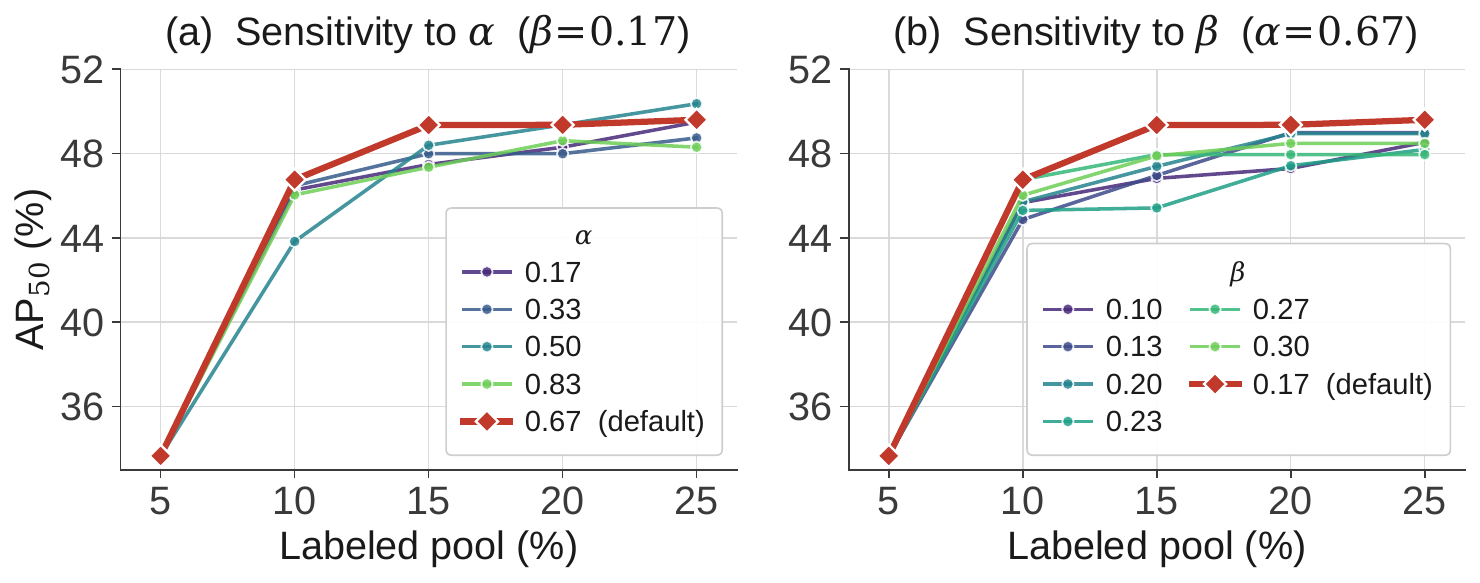}
\caption{\textbf{Single-seed ablation on TinyPerson with YOLOv5 under the two-parameter acquisition score}. (a) Sensitivity to $\alpha$ with $\beta$ fixed; (b) sensitivity to $\beta$ with $\alpha$ fixed. Performance is stable across both, with the default $(\alpha, \beta) = (0.67, 0.17)$ highlighted.}
    \label{fig:ablationStudy_bandSensitivity}
\end{figure}
\paragraph{\textbf{Effect of Acquisition Weights.}}
Fig.~\ref{fig:ablationStudy_bandSensitivity} reports ablation results on TinyPerson with YOLOv5. We vary $\alpha$ and $\beta$ independently while keeping the other fixed. The results are consistent with the intended hierarchy $1 > \alpha > \beta$, recovered boxes carry the strongest acquisition signal as they expose the model's complete detection failures, followed by suppressed boxes that represent fragile detections reliant on unreliable high-frequency cues, while matched-pair discrepancy serves as a fine-grained refinement term.

\begin{table}[ht]
\centering
\footnotesize
\setlength{\tabcolsep}{4pt}
\caption{\textbf{Comparison of sampling times.}
Sampling times are measured in seconds on a single NVIDIA RTX 6000 Ada.
$N$ denotes the unlabeled pool size and $\bar{M}$ denotes the
average number of detections per image.}
\label{tab:R1_timing}
\begin{tabular}{lcc}
\toprule
\textbf{Method} & \textbf{TinyPerson} & \textbf{VisDrone} \\
                & \scriptsize($N{=}4412$, $\bar{M}{=}3.63$)
                & \scriptsize($N{=}36219$, $\bar{M}{=}13.05$) \\
\midrule
Coreset        & 63.92  & 708.69 \\
CDAL           & 105.95 & 1201.24 \\
PPAL           & 169.65 & 9704.38 \\
SALT (Ours)    & 89.03  & 967.09 \\
\bottomrule
\end{tabular}
\end{table}
\paragraph{Computational cost analysis.} The added overhead of SALT is small.
The dual pass requires only FFT, IFFT, and a repeated detection-head forward, while the
computationally dominant backbone is run only once per sample. The comparison between the original and spectrally filtered
predictions in Sec.~\ref{sec:instability_score} has a 
computational complexity of $\mathcal{O}(\bar{M}^2)$ per 
image and $\mathcal{O}(N\bar{M}^2)$ across the unlabeled pool, 
where $N$ is the pool size and $\bar{M}$ is the average 
number of detections per image. SALT is cost-effective because it estimates the informativeness of each image independently and
avoids pairwise comparisons across the unlabeled pool.
Tab.~\ref{tab:R1_timing} compares the sampling time of different active learning methods using FCOS on the VisDrone and TinyPerson datasets. Although Coreset requires less sampling time, 
SALT achieves better detection performance on both datasets. These results demonstrate that SALT is able to balance between computational cost and detection performance.
\section{Conclusion}
In this work, we address the annotation bottleneck in tiny object detection, where labeling objects at this scale is expensive, cognitively demanding, and error-prone, making fully supervised training impractical. We leverage AL as a tool to reduce the annotation burden while retaining competitive detection performance. The fundamental problem we address is that missed detections are the dominant source of error in TOD. By introducing a spectral domain analysis, SALT effectively uncovers these model blind spots. With only 25\% of annotated images, our method reduces the gap to fully supervised performance while outperforming the compared AL methods in nearly every case across four benchmarks on three detectors at four acquisition budgets. 

\paragraph{Acknowledgement.} The work was partially supported by NSF grants 2411453 and 2326309.

\bibliography{aaai2027}
\end{document}